\documentclass{article}

\usepackage{iclr2027_conference,times}

\usepackage{amsmath,amsfonts,bm}

\def\eqref#1{equation~\ref{#1}}

\def\1{\bm{1}}

\DeclareMathAlphabet{\mathsfit}{\encodingdefault}{\sfdefault}{m}{sl}
\SetMathAlphabet{\mathsfit}{bold}{\encodingdefault}{\sfdefault}{bx}{n}

\usepackage{etoolbox}
\AtBeginEnvironment{tabular}{\fontsize{8pt}{9.5pt}\selectfont}
\AtBeginEnvironment{tabularx}{\fontsize{8pt}{9.5pt}\selectfont}

\usepackage{amsmath,amssymb}
\usepackage{booktabs}
\usepackage{graphicx}
\graphicspath{{images/}}
\usepackage{placeins}
\usepackage{multirow}
\usepackage{pifont}
\usepackage{xspace}
\usepackage{url}
\usepackage{hyperref}
\usepackage{xcolor}

\usepackage{microtype}
\usepackage{tabularx}
\usepackage{cleveref}

\title{Depth-Aware Visual Manipulation Relationship Reasoning with Gated Decoder-Layer Aggregation}

\author{Yucen Peng, Xibo Ke \& Weibang Bai\thanks{Corresponding author: Weibang Bai (\texttt{wbbai@shanghaitech.edu.cn}).} \\
School of Information Science and Technology\\
ShanghaiTech University, China}

\iclrfinalcopy

\begin{document}

\maketitle
\lhead{\textit{Manuscript for XXX}}

\begin{abstract}
Object retrieval in cluttered scenes depends on removal order, since an object that appears graspable may still support or constrain its neighbors. Inferring this order from a single observation requires accurate object localization and recovery of a sparse, directed relationship graph over many possible ordered pairs. We propose a depth-aware model for visual manipulation relationship reasoning that jointly detects objects and predicts this graph from aligned RGB-D input. Specifically, DFormerV2-S produces multi-scale RGB-D features, while Deformable DETR generates object queries that are progressively refined across six decoder layers. For each ordered query pair, our relation head constructs a directed representation from every layer and combines the resulting evidence with pair-dependent sigmoid gates. Under the unified end-to-end protocol on the ManipRelaD dataset, the model achieves 31.68\% triplet F1 and 13.91\% full-scene accuracy, improving upon the strongest compared baseline by 8.69 and 2.94 percentage points, respectively.

\end{abstract}

\section{Introduction}
Object retrieval in cluttered scenes depends on more than object visibility or graspability~\citep{ni2019new}. An apparently accessible object may support or mechanically constrain neighboring objects, making removal order essential for reliable manipulation. VMRN~\citep{VMRN} represents such dependencies as a directed graph whose nodes denote objects and whose edges encode pairwise removal precedence. 
This representation complements conventional object detection by enabling robots to understand not only which objects are present and where they are located, but also how inter-object physical relationships constrain the sequence of actions during manipulation or mobile manipulation~\citep{song2026moma, liu2026gazesplat}.
In cluttered scenes where independent objects coexist with stacked dependencies, leaving independent pairs unconnected while encoding directed support dependencies allows a planner to identify which blocking objects must be cleared without disturbing unrelated stacks.

Inferring such a graph from a single RGB-D observation presents two coupled challenges. Occlusion complicates object localization, while relationship reasoning must recover a sparse, directed graph. Only a small fraction of ordered object pairs form valid edges, and reversing their order yields a distinct candidate edge. Aligned depth provides complementary geometric information about object configurations. DFormerV2~\citep{yin2025dformerv2}, for example, uses depth as a geometric prior for visual representation learning. Exploiting this information for relationship prediction requires object representations that preserve fused RGB-D information. Existing approaches use region-pair features~\citep{VMRN}, explicit graph propagation~\citep{Zuo2021GraphBasedVM,9981077}, or Transformer decoder features~\citep{rabino2025modern,im2024egtr} for relationship reasoning. In object-query detectors such as Deformable DETR~\citep{zhu2021deformabledetr}, decoder layers progressively refine representations for localization and contextual reasoning. The relevance of the resulting layer-wise relation evidence can vary across ordered object pairs, motivating selective aggregation of relation evidence across decoder layers.

We therefore propose a depth-aware object-query model that jointly detects objects and predicts a directed manipulation relationship graph from a single RGB-D observation. We employ DFormerV2-S to encode the aligned RGB-D input and a Deformable DETR decoder to progressively refine a fixed set of object queries. At each decoder layer, layer-specific subject and object projections construct a directed representation from the hidden states of every ordered query pair. Pair-dependent gates weight these layer-wise representations, and a lightweight relation MLP predicts each edge from their gated sum. The shared decoder states thereby propagate fused RGB-D cues to the relation head.

Our main contributions are summarized as follows.

\textbf{(1) Depth-aware object-query framework.} We develop a joint framework that encodes aligned RGB-D observations, detects objects with learned queries, and predicts directed manipulation relationships from the resulting decoder states. These depth-conditioned states provide shared representations for object localization and directed edge prediction.

\textbf{(2) Gated decoder-layer aggregation over hidden query states.} Rather than extracting relation cues from self-attention query--key weights or solely from the final decoder output, we construct directed subject--object representations from the refined hidden query states of all six decoder layers via layer-specific projections and aggregate them across layers with pair-dependent sigmoid gates before edge prediction.

\section{Related Work}

\subsection{RGB-D Object Detection and Representation}

Transformer-based object detectors formulate detection as set prediction over a fixed collection of object queries. DETR~\citep{carion2020end} matches learned queries to ground-truth objects through bipartite matching and predicts the complete detection set in parallel. Deformable DETR~\citep{zhu2021deformabledetr} replaces dense attention over feature maps with sparse attention around reference points and operates on multi-scale features, improving convergence and small-object detection. Successive decoder layers refine the queries used for classification and localization, yielding a sequence of instance representations at different stages of the decoding process.

Depth complements RGB appearance with geometric information, and RGB-D methods differ primarily in how they encode and fuse the two modalities. Gupta et al.~\citeyearpar{gupta2014learning} encode depth using a hand-crafted geocentric representation and combine it with RGB features for object detection and segmentation. DFormer~\citep{yin2024dformer} instead learns joint RGB-D representations through RGB-D pretraining and dedicated multimodal blocks. DFormerV2~\citep{yin2025dformerv2} treats depth as a geometric prior and uses depth cues and spatial distances between image tokens to guide self-attention. Our model employs its small variant, DFormerV2-S, as the RGB-D backbone of a Deformable DETR detector and uses the hidden query states from all decoder layers to construct directed object-pair representations for manipulation relationship reasoning.

\subsection{Visual Manipulation Relationship Reasoning}

Visual manipulation relationship reasoning has progressed from pairwise feature extraction to graph-based scene modeling. VMRN~\citep{VMRN} uses object-pairing pooling to learn directed relationships jointly with object detection, while fully connected CRF methods~\citep{yang2018crf,ding2025relationship} impose scene-level consistency on pairwise predictions. GVMRN~\citep{Zuo2021GraphBasedVM} applies graph convolution, GGNN-VMRN~\citep{9981077} uses gated graph propagation, and GSAGED~\citep{GSAGED} combines neighborhood sampling with feature aggregation to capture local and global context. Multi-view methods use complementary observations and, in some cases, explicit 3D geometry. MMRDN~\citep{wang2023mmrdn} combines multi-view image and point-cloud representations, while Dual-GAT~\citep{ding2025dualgat} models object- and relation-level interactions after multi-view feature fusion. Our model instead predicts directed manipulation relationships from a single aligned RGB-D observation and shares depth-aware object-query representations between object detection and relationship prediction.

ManipRelaD~\citep{peng2026maniprelad} provides contact-force-derived MRG annotations and a two-stage RGB-D baseline using object-level point clouds. Our method predicts relationships directly from layer-wise hidden object-query states within a jointly optimized detection and relationship prediction framework.

Recent Transformer-based methods integrate object and relationship prediction within query-based detectors. Adj-Net in DUQIM-Net~\citep{AdjNet} augments a Transformer detector with an adjacency head for hierarchical relationship prediction. D3G~\citep{rabino2025modern} constructs directed edge features from the final decoder queries and refines them with a graph transformer, whereas EF-VMR$^2$N~\citep{chen2026efvmr2n} predicts a fixed-size set of sparse relation triplets. O2O-I-Grasp~\citep{O2OIGrasp} uses interaction queries to jointly predict two objects and their relationship. For scene graph generation, EGTR~\citep{im2024egtr} extracts layer-wise relation cues from self-attention query and key projections together with the final decoder queries and combines them via learned sigmoid gates. D2TriPO-DETR~\citep{D2TriPO} gates query--key (Q--K) pair features and output-query pair features within each decoder layer. While we also adopt pair-dependent sigmoid gating for multi-source aggregation, our formulation differs in its relation source: we construct directed subject--object representations directly from the refined output hidden query states across all six decoder layers, capturing the full instance-refinement trajectory. Orthogonal to action-conditioned world models that simulate physical consequences of candidate actions~\citep{kotar2025psi}, our approach directly recovers an explicit object-level dependency graph from a single RGB-D view in a single forward pass to provide structural ordering priors for downstream planning.

\section{Method}

\begin{figure}[ht]
\centering
\includegraphics[width=0.99\linewidth]{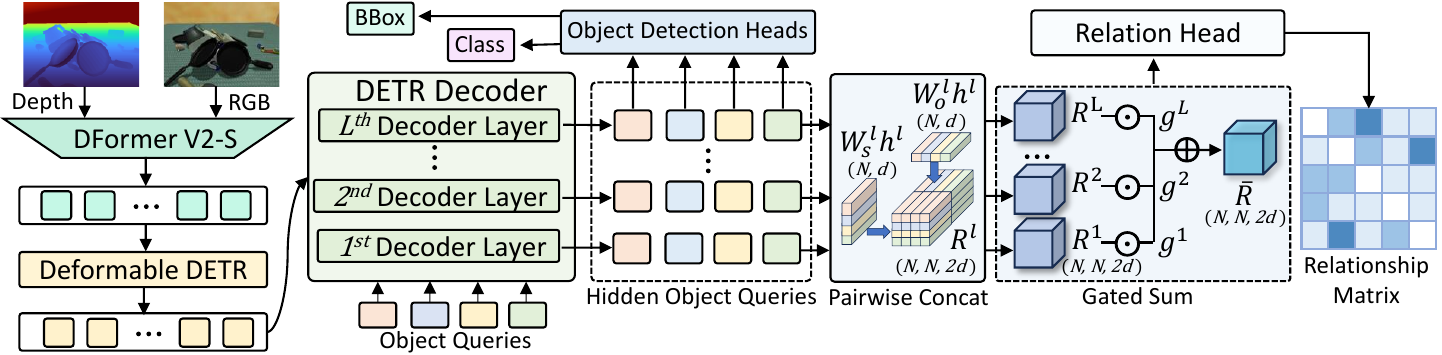}
\caption{Overall framework. DFormerV2-S and Deformable DETR encode an aligned RGB-D observation and refine a fixed set of object queries. The final-layer queries feed the object detection heads, while hidden queries from every decoder layer form ordered pair representations $R^\ell$. Pair-dependent gates $g^\ell$ combine these representations into $\bar{R}$, from which the relation head predicts the $N\times N$ directed manipulation relationship matrix. In the diagram, $W_s^\ell h^\ell$ and $W_o^\ell h^\ell$ denote applying the subject and object projections independently to all $N$ query states at layer $\ell$.}
\label{fig:framework}
\end{figure}

Figure~\ref{fig:framework} summarizes the overall architecture. The model shares RGB-D-conditioned object-query representations between object detection and directed relationship prediction. After detector pretraining, the RGB-D backbone, object detector, gated decoder-layer aggregation module, and relation head are jointly optimized.

\subsection{Problem Formulation}

Let $I\in\mathbb{R}^{H\times W\times3}$ and $D\in\mathbb{R}^{H\times W}$ denote an aligned RGB image and depth map, where $H$ and $W$ are the image height and width. A scene containing $M$ object instances is represented by a directed manipulation relationship graph $G=(V,E)$, where $V=\{v_i\}_{i=1}^{M}$ is the set of object nodes and $E$ is the set of directed edges. For two distinct object indices $i,j\in\{1,\ldots,M\}$, an edge $(i,j)\in E$ indicates that object $i$ should be removed before object $j$. The graph is encoded by a binary adjacency matrix $A\in\{0,1\}^{M\times M}$, where $A_{ij}=1$ if $(i,j)\in E$ and $A_{ii}=0$. Given $(I,D)$, the task is to detect the object instances and predict their manipulation relationship graph.

\subsection{RGB-D Object Query Extraction}

\paragraph{RGB-D Feature Encoding.}
We use DFormerV2-S~\citep{yin2025dformerv2} to encode the aligned RGB image and depth map. RGB is processed by the hierarchical backbone, while the aligned depth map is resized at each stage to construct spatial-depth geometry priors that guide attention. We retain the outputs of the last three stages, with strides $8$, $16$, and $32$ and channel dimensions $128$, $256$, and $512$, respectively. Each output is projected to a common dimension $d=256$. An additional feature level with stride $64$ is generated from the lowest-resolution backbone output, yielding four feature levels for object detection.

\paragraph{Object Query Decoding.}
The projected feature maps are processed by a Deformable DETR encoder--decoder~\citep{zhu2021deformabledetr}. The detector contains six encoder layers, $L=6$ decoder layers, and $N=200$ object queries. Each decoder layer updates the query representations through query self-attention, multi-scale deformable cross-attention, and a feed-forward network. The final decoder outputs are mapped to category logits and normalized bounding boxes. We denote the query hidden states produced by decoder layer $\ell$ as
\begin{equation}
    H^{\ell}=
    \left[h_1^{\ell},\ldots,h_N^{\ell}\right]
    \in\mathbb{R}^{N\times d},
    \qquad \ell=1,\ldots,L,
\end{equation}
where $h_q^{\ell}\in\mathbb{R}^{d}$ is the hidden state of query $q\in\{1,\ldots,N\}$ at decoder layer $\ell$.

\subsection{Gated Decoder-Layer Aggregation}
\label{sec:gated_aggregation}

\paragraph{Layer-Wise Directed Pair Construction.}

For every ordered query pair $(q,t)\in\{1,\ldots,N\}^2$, we construct one directed pair representation from each decoder layer. Layer-specific subject and object projections map the corresponding query states to a shared feature space:
\begin{equation}
    r_{qt}^{\ell}=
    \left[
        W_s^{\ell}h_q^{\ell}
        \parallel
        W_o^{\ell}h_t^{\ell}
    \right]
    \in\mathbb{R}^{2d},
\end{equation}
where $W_s^{\ell},W_o^{\ell}\in\mathbb{R}^{d\times d}$ are learned subject and object projections, respectively, and $\parallel$ denotes concatenation. Stacking the representations of all ordered pairs at decoder layer $\ell$ gives $R^\ell\in\mathbb{R}^{N\times N\times 2d}$, whose $(q,t)$-indexed feature vector is $r_{qt}^{\ell}$. Repeating this construction across the decoder produces $\{R^\ell\}_{\ell=1}^{L}$. The distinct subject and object projections preserve edge direction, so reversing the order of a query pair generally produces a different representation.

\paragraph{Pair-Dependent Gated Sum.}
A shared linear gate maps each layer-wise pair tensor to a gate tensor:
\begin{equation}
    g^{\ell}=
    \sigma\!\left(R^{\ell}W_g+b_g\right)
    \in(0,1)^{N\times N\times 1},
\end{equation}
where $W_g\in\mathbb{R}^{2d\times 1}$ and $b_g\in\mathbb{R}$ are the learnable weight matrix and bias of a linear projection shared across all decoder layers and ordered query pairs. The sigmoid $\sigma(\cdot)$ is applied element-wise, and $g_{qt}^{\ell}$ denotes the gate value for ordered query pair $(q,t)$. The layer-wise tensors are aggregated as
\begin{equation}
    \bar R=
    \sum_{\ell=1}^{L}
    g^\ell\odot R^\ell
    \in\mathbb{R}^{N\times N\times 2d},
\end{equation}
where $\odot$ denotes element-wise multiplication with $g^\ell$ broadcast along the feature dimension. The $(q,t)$-indexed feature vector of $\bar R$ is $\bar r_{qt}=\sum_{\ell=1}^{L}g_{qt}^{\ell}r_{qt}^{\ell}\in\mathbb{R}^{2d}$. The decoder layers represent successive stages of query refinement, so a single fixed layer need not provide the most informative evidence for every ordered pair. The layer-specific projections align these stage-dependent states in a common directed pair space, while the shared gate evaluates the relevance of each source from the pair representation itself. Unlike a softmax across layers, the independent sigmoid coefficients allow several decoder stages to contribute simultaneously and suppress sources that are less informative for a particular pair. The gated sum also preserves a fixed $2d$-dimensional representation regardless of the number of decoder layers, enabling the relation head to use the full query-refinement trajectory without introducing additional relation queries.

\paragraph{Directed Relation Prediction.}
The aggregated representation is processed by a three-layer MLP $f_{\mathrm{rel}}$, with ReLU activations in the first two layers and a scalar relation logit produced by the last layer. The directed relation score and probability are
\begin{equation}
    s_{qt}=f_{\mathrm{rel}}(\bar r_{qt}),
    \qquad
    p_{qt}=\sigma(s_{qt}),
\end{equation}
where $s_{qt}\in\mathbb{R}$ and $p_{qt}\in(0,1)$ are the logit and probability for the directed relation from query $q$ to query $t$, respectively. Applying the relation head to all ordered query pairs produces a matrix of directed relationship probabilities. At inference, the manipulation relationship matrix over the retained object detections is obtained with a relation threshold $\eta$:
\begin{equation}
    \hat A_{qt}=
    \begin{cases}
        \mathbb{I}\!\left(p_{qt}\geq\eta\right), & q\neq t,\\
        0, & q=t,
    \end{cases}
\end{equation}
where $\mathbb{I}(\cdot)$ is the indicator function and $\hat A_{qt}=1$ denotes the predicted directed relation from the object associated with query $q$ to the object associated with query $t$.

\subsection{Training Objective}
After detector pretraining with object-category and bounding-box annotations, relationship training jointly updates the RGB-D backbone, detector, and relation head. A Hungarian assignment matches ground-truth objects to object queries using classification, box $\ell_1$, and generalized IoU (GIoU) costs~\citep{carion2020end,rezatofighi2019generalized}. Let $\pi:\{1,\ldots,M\}\rightarrow\{1,\ldots,N\}$ map each ground-truth object index to its matched query index. For one scene, the relationship loss is binary cross-entropy over the matched, non-diagonal object pairs:
\begin{equation}
    \mathcal{L}_{\mathrm{rel}}=
    \frac{1}{\max\{1,M(M-1)\}}
    \sum_{i=1}^{M}\sum_{\substack{j=1\\j\neq i}}^{M}
    \operatorname{BCEWithLogits}
    \!\left(s_{\pi(i)\pi(j)},A_{ij}\right).
\end{equation}
The denominator is set to one when $M=1$; the empty sum then gives zero relationship loss because the scene has no valid off-diagonal pair. The complete objective combines the focal classification loss~\citep{lin2017focal}, box $\ell_1$ loss, GIoU loss, and relationship loss:
\begin{equation}
    \mathcal{L}=
    \lambda_{\mathrm{cls}}\mathcal{L}_{\mathrm{focal}}
    +\lambda_{\mathrm{box}}\mathcal{L}_{\ell_1}
    +\lambda_{\mathrm{giou}}\mathcal{L}_{\mathrm{giou}}
    +\lambda_{\mathrm{rel}}\mathcal{L}_{\mathrm{rel}}.
\end{equation}
Here, $\mathcal{L}_{\mathrm{focal}}$ supervises object categories, $\mathcal{L}_{\ell_1}$ and $\mathcal{L}_{\mathrm{giou}}$ supervise normalized bounding boxes, and the four $\lambda$ terms are their loss coefficients. Their values for the two training stages are provided in Appendix~\ref{app:implementation}.

\section{Experiments and Evaluation}

\subsection{Experimental Setup and Dataset Statistics}
The ManipRelaD dataset~\citep{peng2026maniprelad} contains 3,036 simulated cluttered tabletop scenes with 1 to 30 objects. The scenes are constructed from 142 OmniObject3D assets spanning 140 semantic categories. Each scene is observed from ten surrounding viewpoints, yielding 30,360 aligned RGB-D image pairs with instance segmentation, 6D object poses, and a directed manipulation relationship graph (MRG). The MRGs are derived automatically from inter-object contact forces recorded after each scene has settled; contact-force measurements are used only to construct the graph annotations and are not required at test time. We partition the dataset by physical scene into approximately 80\%, 10\%, and 10\% training, validation, and test splits (with 316 held-out physical test scenes), and assign all ten views of each scene to the same split. The dataset spans scenes with entirely independent objects, mixed scenes where independent objects coexist with stacked dependencies (87.60\% of multi-object scenes), and fully coupled scenes. Further details on dataset construction, dependency statistics, and annotations are provided in Appendix~\ref{app:dataset}.

\subsection{Benchmark Setup and Baseline Evaluation}

\subsubsection{Implementation Details}
We implement the model in PyTorch and train it in two stages. The DFormerV2-S and Deformable DETR detector is first optimized for at most 50 epochs with an effective batch size of 2. The complete model is then initialized from the pretrained detector and jointly optimized for up to 30 epochs, updating the RGB-D backbone, detector, and relation head together. Both stages use AdamW. Detailed optimization settings, initialization, preprocessing, and checkpoint selection are provided in Appendix~\ref{app:implementation}.

\subsubsection{Evaluation Metrics}
We use a unified end-to-end protocol that evaluates both object detection and directed relationship prediction. Detection is measured by class-averaged AP at an IoU threshold of 0.5 using continuous all-point interpolation (Det. mAP@0.5). After one-to-one object matching, object-pair precision (OP), object-pair recall (OR), and F1 are computed over positive directed subject--relation--object triplets. A predicted triplet is correct only when both object detections are matched to the corresponding ground-truth instances and the directed relationship is correct. Image accuracy (IA) measures the fraction of images whose predicted positive triplet set exactly matches the ground truth. Full-scene accuracy (SceneAcc) additionally requires all objects in an image to be matched one-to-one and every ordered-pair relationship label to be correct. Appendix~\ref{app:edge_evaluation} reports complementary results under a geometry-aligned pairwise edge protocol. Throughout this paper, all reported percentage-point differences are computed from unrounded values.

\subsubsection{Comparison with Existing Methods}

\paragraph{Evaluation Protocol}
All evaluated methods are trained on the same training partition and evaluated on the same balanced test manifest of 3,300 RGB-D samples (110 samples for each object count from 1 to 30), constructed from 2,594 unique view images across the 316 held-out physical test scenes by resampling underrepresented object-count buckets with a fixed random seed. For Det. mAP@0.5, detections are filtered at a confidence threshold of 0.001, followed by class-agnostic non-maximum suppression (NMS) at an IoU threshold of 0.7, and at most 200 detections are retained per image. For relationship evaluation, the confidence threshold is 0.1 and at most 30 detections are retained after the same NMS. These predictions are sorted by detection confidence and greedily matched one-to-one to unused ground-truth instances of the same class, with box IoU strictly greater than 0.5. Relationships are evaluated at a threshold of 0.5 over the matched off-diagonal directed object pairs.

\paragraph{Adaptation of Comparison Methods}
We reproduce three representative manipulation relationship detection methods: VMRN~\citep{VMRN}, D3G~\citep{rabino2025modern}, and EGTR~\citep{im2024egtr}. Each method retains its native architecture and input modality, while its outputs are converted to the same binary directed-relation representation. All methods use the common test-time filtering, matching, and relation threshold described above. Appendix~\ref{app:implementation} provides training and baseline configuration details.

\paragraph{Overall Performance}
\begin{figure}[ht]
    \centering
    \includegraphics[width=0.98\linewidth]{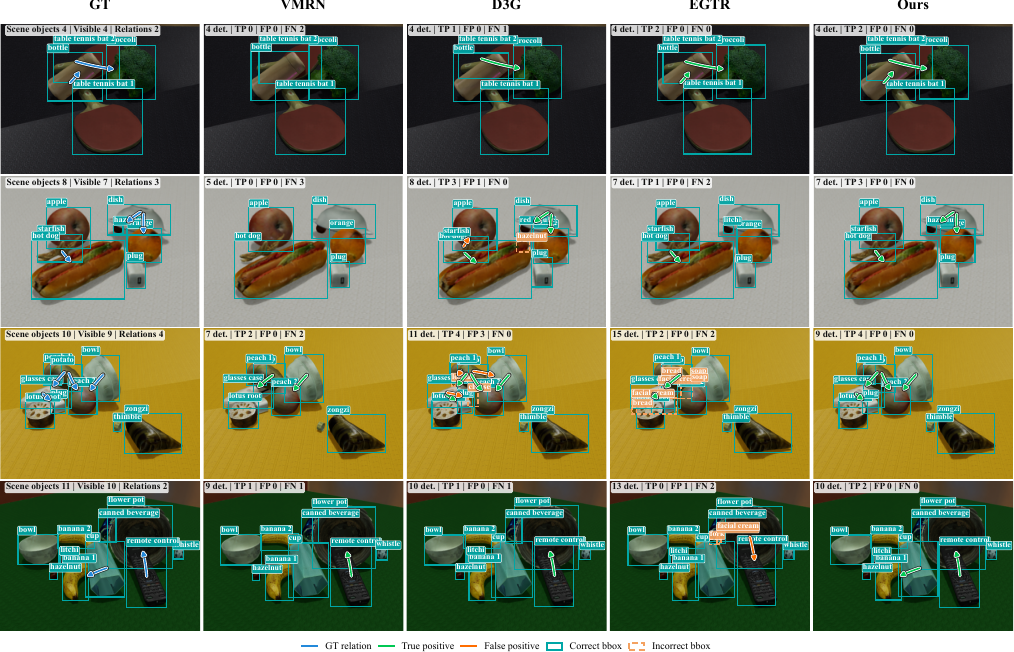}
    \caption{Qualitative comparison on four selected ManipRelaD test scenes containing 4, 8, 10, and 11 objects. Columns show the ground truth, VMRN, D3G, EGTR, and our method. Ground-truth headers report the numbers of scene objects, visible objects, and annotated relationships; prediction headers report detections and relation true positives (TP), false positives (FP), and false negatives (FN).}
    \label{fig:cross_model_qualitative}
\end{figure}

Table~\ref{tab:baseline_overall} shows that our method achieves the strongest overall end-to-end performance, with 90.60\% Det.\ mAP@0.5, 31.68\% triplet F1, 16.24\% IA, and 13.91\% SceneAcc. Among the baselines, D3G achieves the highest triplet F1 and SceneAcc at 22.98\% and 10.97\%, respectively. EGTR achieves the highest baseline Det.\ mAP@0.5 at 78.27\%, with 53.43\% relationship precision and 8.95\% recall. VMRN achieves the highest baseline relationship precision at 59.05\%, with 8.76\% recall. Compared with D3G, our method improves triplet F1 by 8.69 percentage points and SceneAcc by 2.94 percentage points. Relationship precision rises from 26.91\% to 48.23\%, a gain of 21.32 percentage points, and relationship recall rises from 20.05\% to 23.58\%, a gain of 3.53 percentage points. At 48.23\% precision, our method recovers more than $2.6$ times as many valid positive triplets as either EGTR or VMRN. These results show that our method achieves a stronger precision--recall balance under strict end-to-end matching.

\begin{table}[ht]
\centering
\caption{End-to-end comparison on the ManipRelaD dataset.}
\label{tab:baseline_overall}
\setlength{\tabcolsep}{8pt}
\begin{tabular}{lcccccc}
\toprule
Method & mAP@0.5 (\%) & OP (\%) & OR (\%) & F1 (\%) & IA (\%) & SceneAcc (\%) \\
\midrule
VMRN & 61.06 & \textbf{59.05} & 8.76  & 15.25 & \textbf{16.24} & 10.70 \\
D3G  & 77.50 & 26.91          & 20.05 & 22.98 & 14.06          & 10.97 \\
EGTR & 78.27 & 53.43          & 8.95  & 15.34 & 15.52          & 9.67  \\
Ours & \textbf{90.60} & 48.23 & \textbf{23.58} & \textbf{31.68} & \textbf{16.24} & \textbf{13.91} \\
\bottomrule
\end{tabular}
\end{table}

\paragraph{Qualitative Comparison}
Figure~\ref{fig:cross_model_qualitative} compares relationship recovery and false-positive predictions across four selected ManipRelaD scenes. The displayed relation true positives (TP), false positives (FP), and false negatives (FN) are computed after geometry-only Hungarian object matching, whereas Table~\ref{tab:baseline_overall} uses class-aware IoU matching. In the four-object scene, EGTR and our method recover both annotated relationships without false positives, while D3G recovers one and VMRN misses both. Both D3G and our method recover all three annotated relationships in the eight-object scene and all four in the ten-object scene. However, D3G introduces one and three false-positive edges, respectively, while our method introduces none. In these same two scenes, EGTR recovers one and two relationships, respectively, while VMRN recovers none and two. In the eleven-object scene, our method recovers both annotated relationships without false positives; VMRN and D3G each recover one, whereas EGTR misses both and predicts one false-positive edge. Across all four scenes, the number of objects detected by our method matches the number of visible objects, whereas VMRN misses visible objects and D3G and EGTR produce additional detections.

\begin{figure}[ht]
    \centering
    \includegraphics[width=0.95\linewidth]{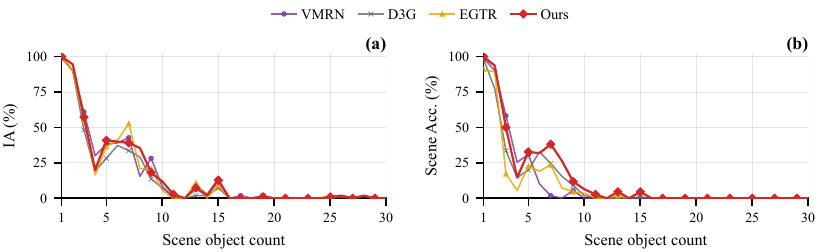}
    \caption{IA and SceneAcc by object count under the unified end-to-end protocol. Each point aggregates 110 ManipRelaD test samples.}
    \label{fig:object_count_exactness}
\end{figure}

\paragraph{Object-Count Sensitivity.}
Figure~\ref{fig:object_count_exactness} compares IA and SceneAcc across 30 object-count subsets, each containing 110 evaluation samples. Both metrics generally decrease as the number of objects increases. IA exhibits subset-dependent rankings: VMRN and EGTR achieve higher scores in some subsets with relatively few objects, whereas our method performs better in others. Our method shows a clearer advantage in SceneAcc, particularly for scenes with 7--10 objects. Across scenes with 2--10 objects, it achieves a mean SceneAcc of 33.94\%, compared with 25.45\% for D3G, 24.65\% for VMRN, and 21.41\% for EGTR, demonstrating more frequent complete-scene recovery in this range. As scene complexity increases, complete recovery becomes rare for all methods with 11--15 objects, and all four methods obtain zero SceneAcc from 16 objects onward. This trend reflects the strict joint criterion that every object must be correctly detected and matched, and every ordered-pair relationship label must be correct. Increasing the number of objects therefore creates more opportunities for an individual detection or relationship error to invalidate an otherwise partially correct scene prediction.

\FloatBarrier

\subsubsection{Ablation Studies}

We evaluate how relation-source construction, decoder-layer aggregation, relation-head capacity, and RGB-D encoding affect the final performance. Table~\ref{tab:ablation_components} summarizes the results, with the full model included as the reference.

\begin{table}[t]
\centering
\caption{Component ablations on the ManipRelaD dataset.}
\label{tab:ablation_components}
\small
\begin{tabular}{lccccc}
\toprule
Ablation & mAP@0.5 (\%) & OP (\%) & OR (\%) & F1 (\%) & IA (\%) \\
\midrule
\multicolumn{6}{@{}l}{\textit{Depth-input}} \\
ResNet-50 RGB encoder & 77.56 & 27.94 & 12.50 & 17.28 & 14.18 \\
RGB + constant depth & \textbf{89.96} & \textbf{47.24} & 15.84 & 23.73 & 15.58 \\
\midrule
\multicolumn{6}{@{}l}{\textit{Gated-sum and Relation-head}} \\
Q--K pairs + final query pair (EGTR-style) & 90.32 & 45.61 & 20.54 & 28.32 & 15.88 \\
Final decoder layer only & \textbf{90.65} & \textbf{49.36} & 22.22 & 30.65 & 15.97 \\
Linear relation head & 90.63 & 42.63 & 20.88 & 28.03 & 15.39 \\
\midrule
Full model & 90.60 & 48.23 & \textbf{23.58} & \textbf{31.68} & \textbf{16.24} \\
\bottomrule
\end{tabular}
\end{table}

\paragraph{Contribution of Depth Input.}
We compare the full RGB-D model with a configuration using a spatially uniform, zero-valued depth channel under the same architecture. The full RGB-D model achieves a relationship recall of 23.58\% and a triplet F1 of 31.68\%, compared with 15.84\% and 23.73\%, respectively, for the constant-depth configuration. The corresponding differences are 7.74 and 7.95 percentage points. Detection mAP@0.5 remains comparable at 90.60\% and 89.96\%, respectively. The performance gap is therefore more pronounced in relationship recovery than in object detection.

\paragraph{RGB-D Encoding and Relation Head.}
The complete DFormerV2-S RGB-D encoder configuration improves Det.\ mAP@0.5 by 13.04 percentage points and triplet F1 by 14.40 points over the ResNet-50 RGB alternative. This comparison evaluates the combined choice of backbone and input modality. For relation prediction, the three-layer MLP improves OP, OR, and F1 over a linear head by 5.61, 2.70, and 3.64 percentage points, respectively, supporting nonlinear prediction from the aggregated pair representations.

\paragraph{Relation Sources and Decoder-Layer Aggregation}
Combining layer-wise Q--K pair features with an additional final-query pair yields a triplet F1 of 28.32\%. Our layer-wise hidden-state construction improves OP, OR, and F1 by 2.62, 3.04, and 3.36 percentage points, respectively, while Det. mAP@0.5 changes by only 0.28 points. Compared with using only the final decoder layer, aggregating hidden-state pair representations from all decoder layers further increases F1 from 30.65\% to 31.68\% and OR from 22.22\% to 23.58\%, with a 0.06-point difference in detection mAP. These comparisons support the layer-wise hidden-state relation sources used in the full model and show that the relation gains are not explained by improved object detection.

\begin{figure}[ht]
    \centering
    \includegraphics[width=0.98\linewidth]{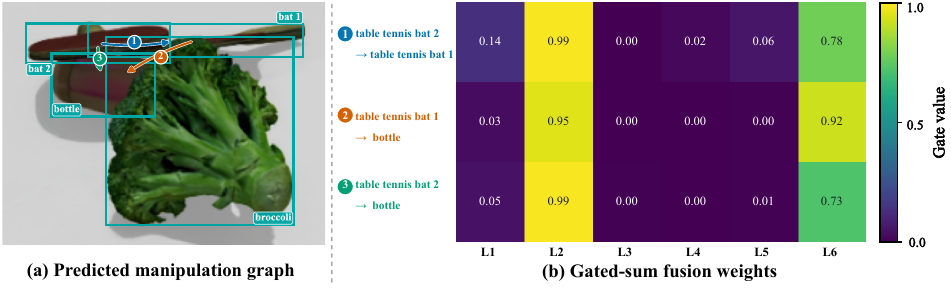}
    \caption{Visualization of gated decoder-layer aggregation in one ManipRelaD test scene. (a) Predicted manipulation graph. (b) Gated-sum fusion weights for three correctly predicted relationships across six decoder layers.}
    \label{fig:gated_layer_weights}
\end{figure}

Figure~\ref{fig:gated_layer_weights} visualizes the independent sigmoid gate coefficients for three correctly predicted relationships in one test scene. The gates emphasize layers 2 and 6 while largely suppressing layers 3--5, illustrating non-uniform decoder-layer aggregation in this example.

\begin{figure}[ht]
    \centering
    \includegraphics[width=0.96\linewidth]{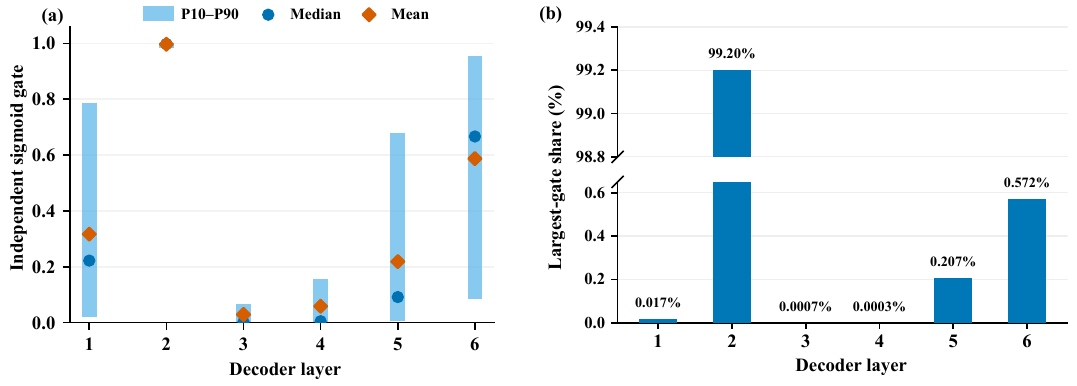}
    \caption{Dataset-level statistics of the six independent sigmoid gates across the 3,300 ManipRelaD test samples. (a) Mean, median, and 10th--90th percentile range for each decoder layer. (b) Percentage of directed object pairs for which each layer has the largest gate value, shown with a broken y-axis. Labels report the exact percentages.}
    \label{fig:dataset_gate_analysis}
\end{figure}

We aggregate the six independent sigmoid gates over all 1,006,248 retained directed object pairs across the 3,300 test samples. The mean gate values from decoder layers 1 through 6 are 0.317, 0.997, 0.029, 0.059, 0.219, and 0.587, respectively. Layer 2 has the largest gate value for 99.20\% of the pairs, showing a strong global preference for this decoder layer. The broad percentile ranges for layers 1, 5, and 6 in Figure~\ref{fig:dataset_gate_analysis} show that their gate values vary across object pairs. These statistics characterize the learned gating behavior. Each layer's contribution to the final prediction depends jointly on its gate value, projected pair representation, and the downstream relation MLP.

\section{Conclusion}

This paper presents a depth-aware object-query framework for visual manipulation relationship reasoning from a single RGB-D observation. The framework uses shared RGB-D-conditioned object-query states for detection and relationship prediction, constructs directed pair representations from every decoder layer, and combines them with pair-dependent gates before edge prediction. Under the unified end-to-end protocol on the ManipRelaD dataset, the model achieves 31.68\% triplet F1 and 13.91\% SceneAcc, improving upon D3G, the strongest compared baseline on these two metrics, by 8.69 and 2.94 percentage points, respectively. The F1 improvement over D3G combines higher relationship precision and recall. The ablation results further show that aggregating hidden-state pairs from all decoder layers increases F1 from 30.65\% to 31.68\% over final-layer-only reasoning, supporting the use of layer-wise relation evidence.

The current study leaves two practical challenges open. First, exact full-scene prediction becomes increasingly difficult as the number of objects grows, with all evaluated methods reaching zero SceneAcc from 16 objects onward. Second, the experiments, including the depth-corruption tests, use simulated, static single-view RGB-D observations. Robustness to real-sensor noise and domain shift, as well as the effect of relationship prediction on downstream grasp execution, requires further evaluation. Future work will evaluate the method with real RGB-D sensors and robot trials, update the predicted relationship graph after each manipulation action, and investigate temporal or actively acquired multi-view observations for highly occluded scenes.

\subsection*{AI use statement}

Generative AI tools were used to polish the manuscript for clarity and readability. They were also used to identify potentially relevant literature for the related work. The authors manually screened all candidate papers, read the original publications, and verified the descriptions of the selected studies. In addition, generative AI tools assisted in refining the color palettes used to visualize experimental results. All plotted values were obtained from verified experimental outputs and were not altered during this process. The authors reviewed all AI-assisted text and visual artifacts and take full responsibility for the final content of the paper.

\subsubsection*{Acknowledgments}

This work was supported by the Key Laboratory of Intelligent Perception and Human-Machine Collaboration (ShanghaiTech University), Ministry of Education.

\bibliography{references}
\bibliographystyle{iclr2027_conference}

\appendix

\section{ManipRelaD Dataset Construction and Annotations}
\label{app:dataset}
This section provides details on the ManipRelaD dataset~\citep{peng2026maniprelad}, including its construction and annotations.

\begin{figure}[ht]
    \centering
    \includegraphics[width=0.95\linewidth]{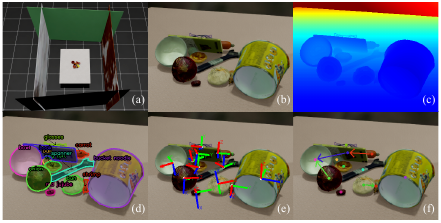}
    \caption{Overview of the ManipRelaD dataset. Panels (a)--(f) show the simulation environment, RGB image, depth map, instance segmentation, 6D object poses, and contact-force-derived MRG, respectively. Reproduced from \citet{peng2026maniprelad}.}
    \label{fig:maniprelad_dataset_overview}
\end{figure}

\paragraph{Dataset Contents.}
The ManipRelaD dataset contains 3,036 cluttered tabletop scenes with 1 to 30 objects and ten views per scene, yielding 30,360 aligned RGB-D image pairs. Each observation is paired with instance segmentation, 6D object poses, and a directed MRG. Figure~\ref{fig:maniprelad_dataset_overview} illustrates the simulation environment together with the observation modalities and annotations.

\begin{figure}[ht]
    \centering
    \includegraphics[width=0.98\linewidth]{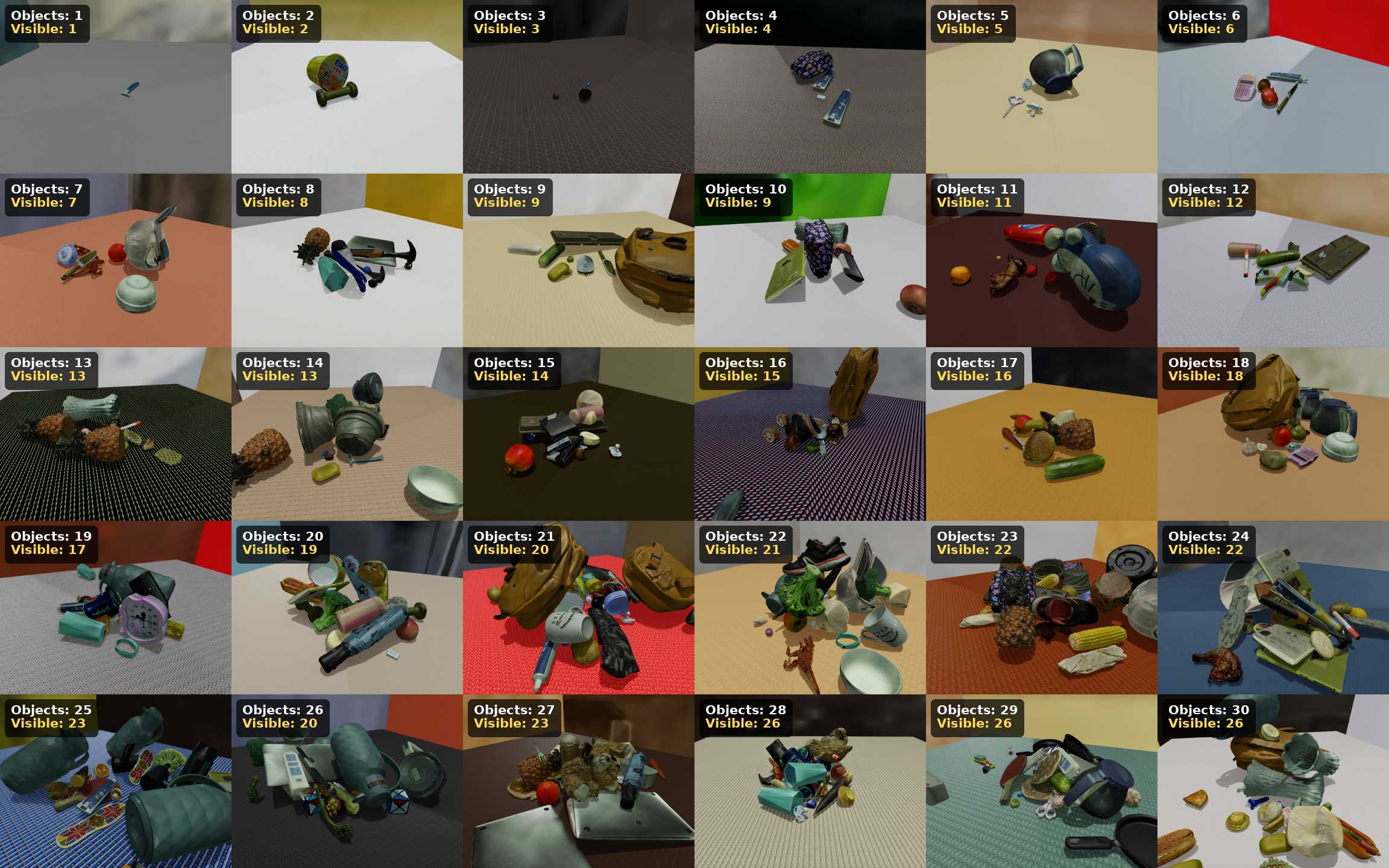}
    \caption{Representative RGB observations of the ManipRelaD dataset for scenes containing 1 to 30 objects.}
    \label{fig:maniprelad_object_count_examples}
\end{figure}

\paragraph{Object Assets and Scene Generation.}
The ManipRelaD dataset is generated in NVIDIA Isaac Sim~\citep{NVIDIA_Isaac_Sim} using 142 textured object assets from OmniObject3D~\citep{omniobject3d}, spanning 140 semantic categories. The assets cover six semantic domains: food (48.6\%), household items (16.9\%), personal care objects (11.3\%), toys (8.5\%), office items (7.7\%), and tools (7.0\%). For each scene, objects are sampled and initialized in vertical layers above a bounded tabletop region, with a minimum separation between their initial positions. Their poses and linear velocities are slightly perturbed before the objects are released under gravity and allowed to settle into a stable cluttered arrangement. The tabletop and background appearances are randomized using scanned physically based rendering materials from ambientCG~\citep{ambientcg}. Ten cameras are sampled from a spherical band around the workspace, subject to a minimum angular separation and small roll perturbations, yielding ten aligned RGB-D observations of each settled scene. Figure~\ref{fig:maniprelad_object_count_examples} shows representative RGB observations across the complete range of scene object counts from 1 to 30.

\paragraph{Pairwise Contact-Force Acquisition.}
After a scene settles, we construct its MRG from pairwise inter-object contact forces. We extend the Isaac Lab contact sensor~\citep{isaaclab} with the low-level PhysX contact-reporting interface in Isaac Sim~\citep{NVIDIA_Isaac_Sim} to recover pair-specific normal-force measurements. Separate contact-filter entries isolate object--object interactions from object--table support, and the normal-force vectors over all contact points are summed for each object pair at every simulation step.

\paragraph{MRG Annotation from Contact Forces.}
Let $\mathbf{F}_{ij}^{(t)}$ denote the aggregated normal contact force exerted by candidate supporter $i$ on object $j$ at simulation step $t$. The upward unit vector is $\mathbf{n}_{\mathrm{up}}=-\mathbf{g}/\|\mathbf{g}\|_2$, where $\mathbf{g}$ is the gravitational-acceleration vector. We retain forces with nonnegative upward components and average their contributions over $T=6$ consecutive simulation steps:
\begin{align}
\chi_{ij}^{(t)}
&=\mathbb{I}\!\left(
\mathbf{F}_{ij}^{(t)}\!\cdot\!\mathbf{n}_{\mathrm{up}}\geq 0
\right), \\
u_{ij}
&=\frac{1}{T}\sum_{t=1}^{T}
\chi_{ij}^{(t)}
\left(\mathbf{F}_{ij}^{(t)}\!\cdot\!\mathbf{n}_{\mathrm{up}}\right), \\
m_{ij}
&=\frac{1}{T}\sum_{t=1}^{T}
\chi_{ij}^{(t)}\left\|\mathbf{F}_{ij}^{(t)}\right\|_2 .
\end{align}
Here, $u_{ij}$ is the time-averaged upward contribution, while $m_{ij}$ averages the per-step force magnitudes after the upward-component test. Let $\mathcal{S}_j$ be the set of active candidate supporters of object $j$, excluding $j$ itself, and define $U_j=\sum_{k\in\mathcal{S}_j}u_{kj}$ and $M_j=\sum_{k\in\mathcal{S}_j}m_{kj}$. Their normalized contributions are
\begin{equation}
\begin{aligned}
r_{ij}^{\mathrm{up}}
&=
\begin{cases}
u_{ij}/U_j, & U_j>\epsilon_{\mathrm{norm}},\\
0, & \text{otherwise},
\end{cases} \\
r_{ij}^{\mathrm{mag}}
&=
\begin{cases}
m_{ij}/M_j, & M_j>\epsilon_{\mathrm{norm}},\\
0, & \text{otherwise},
\end{cases}
\qquad \epsilon_{\mathrm{norm}}=10^{-8}.
\end{aligned}
\end{equation}
The manipulation relationship is then assigned by
\begin{equation}
A_{ji}
=
\mathbb{I}\!\left(
r_{ij}^{\mathrm{up}}\geq\tau
\;\lor\;
r_{ij}^{\mathrm{mag}}\geq\tau
\right),
\qquad \tau=0.1.
\end{equation}

This criterion maps the physical interaction of supporter $i$ on object $j$ to the manipulation edge $j\rightarrow i$, indicating that $j$ should be removed before $i$. The upward term measures vertical support, while the magnitude term retains the lateral components of qualifying normal-force vectors.

\paragraph{Dataset Comparison.}

Table~\ref{tab:dataset_comparison} compares ManipRelaD with related object-centric datasets in terms of annotations, scale, scene complexity, and data source. ManipRelaD jointly provides RGB-D observations, instance segmentation, 6D object poses, and automatically generated pairwise MRG annotations derived from inter-object contact forces.

\begin{table*}[htbp]
\centering
\small
\caption{Comparison with Related Object-Centric Datasets. Reproduced from \citet{peng2026maniprelad}.}
\resizebox{\textwidth}{!}{\begin{tabular}{lcccccccccc}
\toprule
\multirow{2}*[-0.8em]{\textbf{Dataset}} 
& \multicolumn{4}{c}{\textbf{Annotations}} 
& \multicolumn{3}{c}{\textbf{Scale}} 
& \multicolumn{2}{c}{\textbf{Scene Complexity}} 
& \multirow{2}*[-0.8em]{\begin{tabular}[c]{@{}c@{}}\textbf{Dataset}\\ \textbf{Type}\end{tabular}} \\

\cmidrule(lr){2-5}
\cmidrule(lr){6-8}
\cmidrule(lr){9-10}

 & Modality & Segm. & Obj. Pose & \begin{tabular}[c]{@{}c@{}}MRG\\(Labeling)\end{tabular}
 & Object Set & Scenes & Images 
 & \begin{tabular}[c]{@{}c@{}}Objects\\per Scene\end{tabular} 
 & \begin{tabular}[c]{@{}c@{}}Environment\\ Type(s)\end{tabular} &  \\
\midrule

CEPB~\citep{CEPB_dataset} 
& RGB-D & \ding{51} & \ding{51} & \ding{55} 
& 40 & 50K & 1.5M & $\leq$40 & bin & sim \\

OCID-Ref~\citep{wang-etal-2021-ocid} 
& RGB + point cloud & \ding{51} & \ding{55} & \ding{55} 
& 58 cat. & 2.3K & 2.3K & $\sim$7.7 & table, floor & real \\

YCB-Video~\citep{xiang2018posecnn} 
& RGB-D & \ding{51} & \ding{51} & \ding{55} 
& 21 & 92 & 130K & $\sim$4.5 & table & real \\

T-LESS~\citep{tless} 
& RGB-D & \ding{51} & \ding{51} & \ding{55} 
& 30
& \begin{tabular}[c]{@{}c@{}}30 train seq.\\20 test scenes\end{tabular}
& \begin{tabular}[c]{@{}c@{}}$\sim$39K train\\$\sim$10K test\\per sensor\end{tabular}
& \begin{tabular}[c]{@{}c@{}}1 (train)\\$\sim$7 (test)\end{tabular}
& \begin{tabular}[c]{@{}c@{}}isolated (train)\\table (test)\end{tabular} & real \\

PACE~\citep{PACE} 
& RGB-D & \ding{51} & \ding{51} & \ding{55} 
& \begin{tabular}[c]{@{}c@{}}238 (real)\\931 (sim.)\end{tabular}
& \begin{tabular}[c]{@{}c@{}}300 videos (real)\\-- (sim.)\end{tabular}
& \begin{tabular}[c]{@{}c@{}}55K (real)\\100K (sim.)\end{tabular}
& \begin{tabular}[c]{@{}c@{}}$\sim$4.7 (real)\\$\sim$24 (sim.)\end{tabular}
& \begin{tabular}[c]{@{}c@{}}indoor (real)\\synthetic clutter (sim.)\end{tabular} & real, sim \\

GraspNet-1B~\citep{graspnet} 
& RGB-D & \ding{51} & \ding{51} & \ding{55} 
& 88 & 190 & 97K & $\sim$8.9 & table & real \\

GraspClutter6D~\citep{GraspClutter6D} 
& RGB-D & \ding{51} & \ding{51} & \ding{55} 
& 200 & 1000 & 52K & $\sim$14.1 & bin, shelf, table & real \\

VMRD~\citep{VMRN} 
& RGB & \ding{55} & \ding{55} & \begin{tabular}[c]{@{}c@{}}\ding{51}\\(Manual)\end{tabular}
& $\sim$200 & -- & 5.2K & $\sim$3.4 & table & real \\

REGRAD~\citep{REGRAD} 
& RGB-D & \ding{51} & \ding{51} & \begin{tabular}[c]{@{}c@{}}\ding{51}\\(Automatic,removal)\end{tabular}
& 50K & 111.8K & 900K & 1--20 & table & sim \\

MetaGraspNetV2~\citep{MetaGraspNetV2} 
& RGB-D & \ding{51} & \ding{51} & \begin{tabular}[c]{@{}c@{}}$\triangle$\textsuperscript{a}\\(Rule-based)\end{tabular}
& 82
& \begin{tabular}[c]{@{}c@{}}8K (sim.)\\800 (real)\end{tabular}
& \begin{tabular}[c]{@{}c@{}}296K (sim.)\\3.2K (real)\end{tabular}
& \begin{tabular}[c]{@{}c@{}}10 (sim.)\\15 (real)\end{tabular} & bin & sim, real \\

Yan et al.~\citeyearpar{yan2026learning} 
& RGB-D & \ding{55} & \ding{55} & \begin{tabular}[c]{@{}c@{}}$\triangle$\textsuperscript{b}\\(VLM-generated)\end{tabular}
& \begin{tabular}[c]{@{}c@{}}5 cat. (sim.)\\2 cat. (real)\end{tabular}
& --
& \begin{tabular}[c]{@{}c@{}}163K (sim.)\\33K (real)\end{tabular}
& \begin{tabular}[c]{@{}c@{}}24, 36, 60 (sim.)\\-- (real)\end{tabular} & table & sim, real \\

\bf{ManipRelaD dataset}
& RGB-D & \ding{51} & \ding{51} &
\begin{tabular}[c]{@{}c@{}}
\ding{51}\\
(Automatic, \bf{contact-force})
\end{tabular}
& 142 & 3.0K & 30.4K & 1--30 & table & sim \\[1.5ex]
\bottomrule
\end{tabular}
}

\par
\vspace{1mm}
\noindent
\parbox{\textwidth}{\footnotesize 
\ding{51}, $\triangle$, and \ding{55} indicate explicit pairwise MRG annotations, related but non-equivalent supervision, and no MRG-related supervision, respectively. 
\textsuperscript{a}\, MetaGraspNetV2 uses rule-based, occlusion-derived object-layout graphs.
\textsuperscript{b}\, Yan et al. use a VLM with spatial priors for global removal-order supervision.
}
\label{tab:dataset_comparison}
\end{table*}

\section{Implementation and Reproducibility}
\label{app:implementation}

\paragraph{Model Configuration.}
The Deformable DETR detector uses eight attention heads, four sampling points in each deformable attention module, and feed-forward layers with dimension 1024. The relation predictor is the three-layer MLP described in Section~\ref{sec:gated_aggregation}. During the second training stage, the RGB-D backbone, detector, gated decoder-layer aggregation, and relation predictor are optimized jointly.

\paragraph{Input Processing and Augmentation.}
The model does not assume a fixed input height and width. At test time, each RGB-D observation is resized while preserving its aspect ratio so that the shorter side is 800 pixels and the longer side does not exceed 1333 pixels; samples are dynamically padded within each batch. Stage-2 training applies synchronized random horizontal flipping and multi-scale resizing to RGB and depth. The shorter side is sampled between 480 and 800 pixels, either directly or after an intermediate resize to 400, 500, or 600 pixels. RGB channels are normalized with ImageNet mean $[0.485,0.456,0.406]$ and standard deviation $[0.229,0.224,0.225]$. Invalid, non-finite, or nonpositive depth values are set to zero. Depth is then clipped to $[0,2.0]$\,m, divided by 2, and standardized with mean 0.48 and standard deviation 0.28 before being supplied as the fourth input channel.

In Stage 1, the DFormerV2-S backbone is initialized from the official pretrained RGB-D weights~\citep{yin2025dformerv2}, while the Deformable DETR encoder--decoder and detection heads are randomly initialized; Stage 2 initializes the backbone and detector from the Stage-1 checkpoint with the lowest validation loss. Both stages use AdamW. The first stage uses an effective batch size of 2 for at most 50 epochs. The backbone, reference-point, and sampling-offset parameter groups use a learning rate of $1\times10^{-5}$, while the remaining detector parameters use $1\times10^{-4}$. The second stage uses a batch size of 2, 32-bit precision, eight data-loading workers, and no gradient accumulation for at most 30 epochs. Its low-learning-rate parameter group, which includes the backbone, uses $2\times10^{-7}$; the remaining pretrained detector parameters use $2\times10^{-6}$; and the newly initialized relation modules use $2\times10^{-4}$. Both stages use a weight decay of $1\times10^{-4}$, gradient clipping at 0.1, and no learning-rate scheduler. The focal classification, box $\ell_1$, and GIoU loss coefficients are $\lambda_{\mathrm{cls}}=2$, $\lambda_{\mathrm{box}}=5$, and $\lambda_{\mathrm{giou}}=2$ in both stages. The second stage additionally uses the connectivity binary cross-entropy with $\lambda_{\mathrm{rel}}=30$.

Stage 1, Stage 2, and evaluation use random seed 42 with fixed worker seeds. During Stage 2, validation loss is monitored after every epoch, and early stopping uses a patience of ten epochs. Training terminates at epoch 18, and the epoch-8 checkpoint, which attains the minimum validation loss of 3.5522, is used for evaluation.

\paragraph{Baseline Configuration.}
The comparison models are trained on the same scene-level training split and evaluated by the same end-to-end evaluator. VMRN uses the F-VMRN configuration with a ResNet-101 detector. D3G retains its object-query graph formulation, and EGTR retains its RGB object-query detector and decoder-based relation extraction branch. Each baseline retains its original architecture and input modality. For evaluation, all model outputs are converted to binary directed relation scores and processed with the metric-specific detection thresholds and maximum detection counts, class-agnostic NMS, object-matching rule, and relation threshold described in the main paper.

\section{Additional Evaluation and Model Analysis}
\label{app:additional_analysis}

\subsection{Geometry-Aligned Pairwise Edge Evaluation}
\label{app:edge_evaluation}

\paragraph{Protocol and Metrics.}
To examine directed relationship scores independently of class-aware hard-IoU matching, we complement the main end-to-end evaluation with a geometry-aligned pairwise edge protocol. The protocol uses the same balanced manifest of 3,300 test samples and the same detection and relation post-processing settings. Predicted and ground-truth objects are assigned one-to-one by a DETR-style Hungarian cost that combines normalized-box $\ell_1$ distance and GIoU with weights of 5 and 2, respectively, without a classification cost or a hard IoU cutoff. Edge AP pools the continuous scores and binary labels of all valid off-diagonal directed pairs. Edge OP, Edge OR, and Edge F1 are computed from predictions thresholded at 0.5, while Edge IA measures the percentage of images whose complete valid directed-edge graph is correct. GT/Pred denotes the ground-truth and predicted positive-edge ratios. These metrics characterize relationship prediction after spatial alignment and complement the unified end-to-end results in the main paper.

\paragraph{Overall Comparison.}
Our method achieves the highest Edge AP, F1, IA, OP, and OR in Table~\ref{tab:edge_protocol_overall}. It reaches 43.32\% Edge AP and 35.80\% Edge F1, exceeding D3G, the strongest baseline on these two metrics, by 6.46 and 2.47 percentage points, respectively. Compared with D3G, our method increases Edge OP from 52.71\% to 61.64\% while also improving Edge OR from 24.36\% to 25.22\%, yielding a better precision--recall balance. It also attains the highest Edge IA of 17.58\%. Despite predicting a smaller proportion of positive edges than D3G (1.22\% versus 1.38\%), our method achieves both higher precision and higher recall.

\begin{table}[ht]
\centering
\caption{Pairwise edge evaluation on ManipRelaD.}
\label{tab:edge_protocol_overall}
\setlength{\tabcolsep}{8pt}
\begin{tabular}{lcccccc}
\toprule
Method & Edge AP (\%) & F1 (\%) & IA (\%) & OP (\%) & OR (\%) & GT/Pred (\%) \\
\midrule
VMRN
& 20.28 & 15.90 & 16.30 & 61.58 & 9.13 & 2.98/0.44 \\
D3G
& 36.86 & 33.32 & 16.09 & 52.71 & 24.36 & 2.98/1.38 \\
EGTR
& 29.32 & 16.60 & 15.73 & 59.19 & 9.65 & 2.98/0.49 \\
Ours
& \textbf{43.32} & \textbf{35.80} & \textbf{17.58} & \textbf{61.64} & \textbf{25.22} & 2.98/1.22 \\
\bottomrule
\end{tabular}
\end{table}

\begin{figure}[h]
    \centering
    \includegraphics[width=\linewidth]{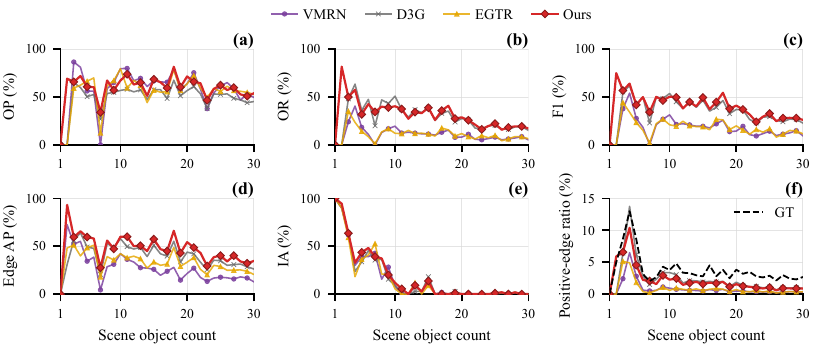}
    \caption{Pairwise edge metrics by scene object count on ManipRelaD. Panels (a)--(f) report OP, OR, F1, Edge AP, IA, and the predicted positive-edge ratio, respectively; the dashed curve in panel (f) denotes the ground-truth ratio. Each point aggregates 110 test samples.}
    \label{fig:edge_protocol_by_count}
\end{figure}

\paragraph{Object-Count Sensitivity.}
Figure~\ref{fig:edge_protocol_by_count} shows that our method achieves the highest Edge AP in 28 of the 29 object-count subsets from 2 to 30 objects, and the highest Edge F1 in 25 subsets, including one tie. D3G achieves higher recall in several subsets, while our method maintains higher precision than D3G throughout the 2--30 object range. Together, these results show that the gains in edge ranking and precision--recall balance extend across most scene sizes. The one-object subset contains no valid off-diagonal pair; its OP, OR, F1, and Edge AP are therefore reported as zero, while its Edge IA is 100\%.

\subsection{Relation-Threshold Sensitivity}
\label{app:threshold_sensitivity}

\paragraph{Protocol.}
We measure threshold sensitivity under the unified end-to-end protocol used for the main comparison. Detection outputs, post-processing, and class-aware one-to-one object matches are held fixed while the relation threshold is swept from 0 to 1 in increments of 0.005.

\paragraph{Precision--Recall Trade-off.}

\begin{figure}[h]
    \centering
    \includegraphics[width=0.95\linewidth]{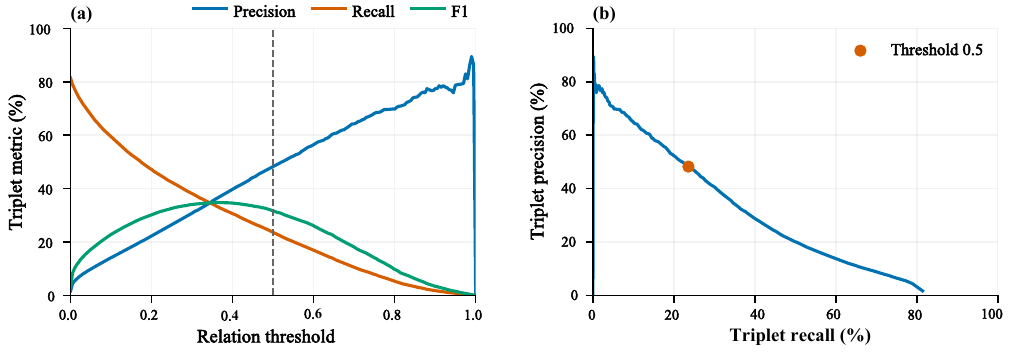}
    \caption{Relation-threshold sensitivity on ManipRelaD with fixed detections and object matches. (a) Triplet precision, recall, and F1 as the relation threshold varies; the dashed line marks the reported threshold of 0.5. (b) Triplet precision--recall curve, with the same operating point highlighted.}
    \label{fig:relation_threshold_sensitivity}
\end{figure}
At the fixed threshold of 0.5, the sweep exactly reproduces the reported OP, OR, and F1 of 48.23\%, 23.58\%, and 31.68\%, respectively. Figure~\ref{fig:relation_threshold_sensitivity} shows that lowering the threshold increases relation recall at the cost of precision. The test-set curve reaches its maximum F1 of 34.77\% at a threshold of 0.355, with an OP of 35.80\% and an OR of 33.80\%. Because this point is identified by scanning the test set, it is used only to characterize score sensitivity; all reported model comparisons retain the fixed threshold of 0.5.

\subsection{Robustness to Depth Corruption}
\label{sec:depth_robustness}

We evaluate the trained RGB-D model under test-time depth corruption without retraining. We consider additive zero-mean Gaussian noise with standard deviations of 5, 10, 20, and 50~mm, missing rectangular regions covering 10\%, 25\%, and 50\% of the image area, and complete depth dropout. Gaussian noise is applied to valid depth pixels, while missing depth values are set to zero. All corruptions are applied before depth preprocessing, with the RGB input and evaluation protocol unchanged. Table~\ref{tab:depth_robustness} reports the results.

\begin{table}[ht]
\centering
\caption{Robustness to depth corruption on ManipRelaD.}
\label{tab:depth_robustness}
\begingroup
\small
\setlength{\tabcolsep}{4.5pt}
\renewcommand{\arraystretch}{1.15}
\begin{tabular}{lcccccc}
\toprule
Depth input & mAP@0.5 (\%) & OP (\%) & OR (\%) & F1 (\%) & IA (\%) & SceneAcc (\%) \\
\midrule
Clean & 90.60 & 48.23 & 23.58 & 31.68 & 16.24 & 13.91 \\
\midrule
Gaussian, $\sigma=$ 5\,mm  & 90.56$\pm$0.04 & 47.93$\pm$0.15 & 23.41$\pm$0.08 & 31.46$\pm$0.05 & 16.14$\pm$0.08 & 13.82$\pm$0.06 \\
Gaussian, $\sigma=$ 10\,mm & 90.54$\pm$0.09 & 47.38$\pm$0.22 & 23.06$\pm$0.05 & 31.02$\pm$0.09 & 16.16$\pm$0.06 & 13.77$\pm$0.13 \\
Gaussian, $\sigma=$ 20\,mm & 90.24$\pm$0.08 & 45.79$\pm$0.48 & 22.01$\pm$0.14 & 29.73$\pm$0.23 & 15.88$\pm$0.18 & 13.49$\pm$0.06 \\
Gaussian, $\sigma=$ 50\,mm & 89.32$\pm$0.06 & 40.80$\pm$0.36 & 19.37$\pm$0.14 & 26.27$\pm$0.20 & 15.39$\pm$0.13 & 12.61$\pm$0.29 \\
\midrule
Missing region, 10\% & 86.73$\pm$0.06 & 34.09$\pm$1.07 & 17.78$\pm$0.25 & 23.37$\pm$0.46 & 13.68$\pm$0.49 & 9.70$\pm$0.27 \\
Missing region, 25\% & 84.29$\pm$0.16 & 29.62$\pm$0.40 & 15.67$\pm$0.29 & 20.49$\pm$0.34 & 12.60$\pm$0.27 & 8.25$\pm$0.21 \\
Missing region, 50\% & 83.69$\pm$0.08 & 32.10$\pm$0.32 & 17.21$\pm$0.16 & 22.41$\pm$0.21 & 13.55$\pm$0.16 & 6.79$\pm$0.20 \\
\midrule
Full depth dropout & 82.92 & 35.35 & 16.22 & 22.23 & 14.70 & 3.33 \\
\bottomrule
\end{tabular}

\par\vspace{1mm}
\noindent
\parbox{\linewidth}{\footnotesize
Results follow the unified end-to-end protocol.
Mean $\pm$ sample standard deviation is reported over three
corruption seeds (101, 202, 303) with a fixed checkpoint.
}
\endgroup
\end{table}

The model is less sensitive to additive depth noise than to missing depth regions under the tested conditions. Triplet F1 decreases from 31.68\% on clean depth to 31.02\% at $\sigma=10$~mm and 29.73\% at $\sigma=20$~mm, with a larger reduction to 26.27\% at $\sigma=50$~mm. Missing regions reduce triplet F1 to 20.49--23.37\%. Although F1 does not decrease monotonically with missing area, detection mAP and SceneAcc decline as the missing area increases. Under complete depth dropout, triplet F1 is 22.23\% and SceneAcc falls from 13.91\% to 3.33\%, showing a substantial effect on complete scene predictions.

\subsection{Systematic Qualitative Error Analysis}
\label{app:error_analysis}
We audit the complete test cache and select one distinct physical scene from each of three predefined error categories, restricting candidates to scenes with 10--14 ground-truth objects and 2--6 positive ground-truth relations. This selection separates relation-only errors under complete object matching from errors coupled with imperfect detection.

\begin{figure}[ht]
    \centering
    \includegraphics[width=0.96\linewidth]{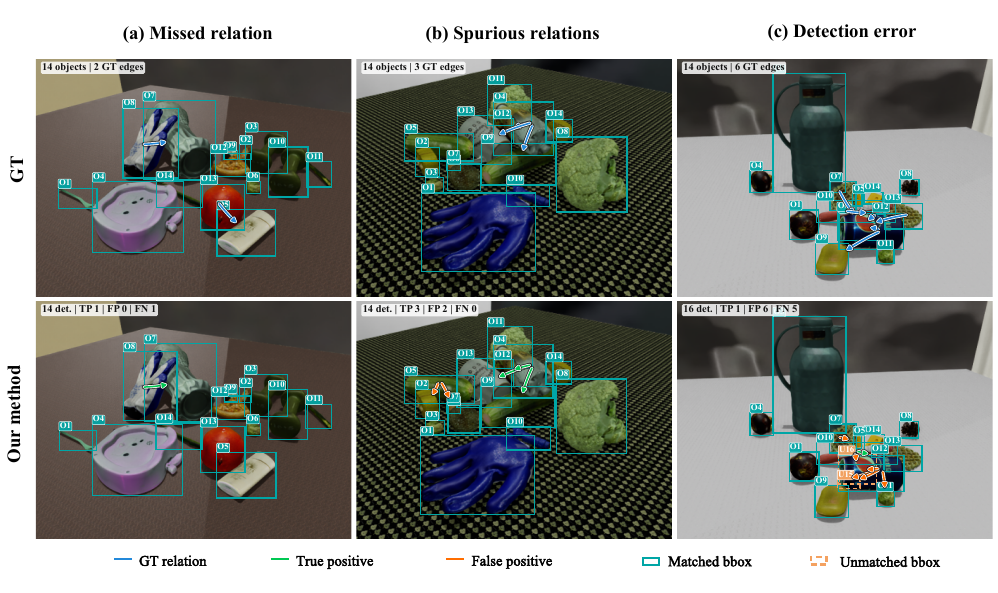}
    \vspace{-2mm}
    \caption{Systematically selected error cases. Columns (a)--(c) show a missed relation with all objects matched, spurious relations with all objects matched, and relation errors coupled with unmatched detections, respectively. Ground truth is shown above the corresponding prediction.}
    \label{fig:systematic_error_cases}
\end{figure}
In Figure~\ref{fig:systematic_error_cases}(a), all 14 objects are matched, and the model recovers one of the two ground-truth relations without introducing a false positive. In Figure~\ref{fig:systematic_error_cases}(b), all 14 objects are again matched, and all three ground-truth relations are recovered, together with two false-positive edges. Figure~\ref{fig:systematic_error_cases}(c) contains 14 ground-truth objects, of which 13 are matched, as well as three unmatched predictions; the resulting graph contains one true-positive, five false-negative, and six false-positive relations. The first two cases isolate missed and spurious relation predictions, whereas the third illustrates how object-detection errors propagate to the predicted relationship graph.

\vfill
\end{document}